\documentclass[10pt,twocolumn,letterpaper]{article}
\usepackage[pagenumbers]{cvpr} 

\ifdefined\pdfminorversion
\fi

\usepackage{colortbl}
\usepackage{multirow}
\usepackage{tabularx}
\usepackage{algorithm}
\usepackage{algpseudocode}

\definecolor{cvprblue}{rgb}{0.21,0.49,0.74}
\usepackage[pagebackref,breaklinks,colorlinks,allcolors=cvprblue]{hyperref}

\def\confName{CVPR}
\def\confYear{2027}

\title{EQ-ICS: Efficient and  High-Quality Training-Free In-Context Segmentation}

\author{
Chaofan Ma$^{1}$ \quad Jiale Cao$^{1}$ \quad Jin Xie$^{2}$ \quad
Aiping Yang$^{1}$ \quad Yanwei Pang$^{1}$\\
$^{1}$Tianjin University~~~~$^{2}$Chongqing University
}

\makeatletter
\let\eqics@author\@author
\let\eqics@and\and
\let\eqics@maketitle\maketitle
\let\eqics@innermaketitle\@maketitle
\makeatother

\begin{document}
\maketitle

\begin{abstract}
In-context segmentation (ICS) aims to segment a specified concept in a target
image according to an annotated reference example. To improve segmentation performance, existing training-free methods usually combine vision foundation model with an additional heavy segmentor SAM or complex clustering and aggregation pipeline. In this paper, we propose  an efficient and high-quality training-free framework, named EQ-ICS, which does not require such heavy or complex processing by exploiting intrinsic feature and attention information in DINOv3. Our EQ-ICS contains three components, including reference-target dual-branch contrast (RefDC), reference-guided attention
propagation (RefAP), and target-similarity foreground recovery (TarFR). RefDC and RefAP jointly exploit the information from reference image to improve segmentation. Specifically, RefDC leverages patch-level and global-level reference-target contrastive information  to adaptively generate the target mask logits, while RefAP dynamically selects the most effective attention heads to improve target mask logits according to their performance on occluded reference masks. Complementing these reference-guided modules, TarFR further exploits patch-level similarity map within target image to recover some missed foreground patches from background. 
Extensive experiments across nine datasets, covering one-shot semantic, part, and personalized
segmentation, demonstrate the effectiveness and efficiency of our EQ-ICS. For example, our EQ-ICS achieves an average mIoU score of 60.0\%, outperforming the existing training-free approach INSID3 by 4.9\% while operating at 2.94$\times$ inference speedup. 
Our source code:
\url{https://github.com/nano-fly/EQ-ICS}
\end{abstract}

\section{Introduction}
\label{sec:intro}

\begin{figure}[t]
\centering
\footnotesize
\includegraphics[width=\columnwidth]{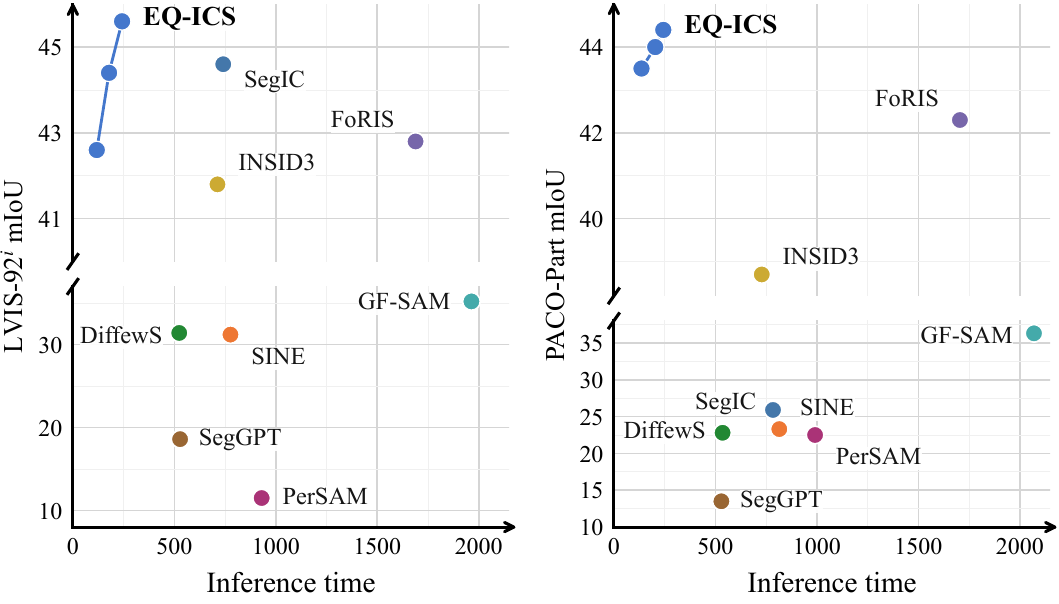}
\caption{\textbf{Comparison in terms of accuracy (mIoU) and inference time (ms)} on LVIS-92$^{i}$ (left) and PACO-Part (right). The inference time is reported using NVIDIA RTX3090 GPU. Three points in our EQ-ICS denote the results under different input resolutions. Our EQ-ICS have the best trade-off between segmentation accuracy and inference speed compared to existing approaches such as training-based SegIC \cite{meng2024segic} and training-free INSID3 \cite{cuttano2026insid3}.}

\label{fig:accuracy_efficiency}
\end{figure}

Image segmentation is a fundamental task in computer vision that assigns
pixels to different semantic regions~\cite{long2015fcn,he2017maskrcnn,chen2018deeplab}, serving as a foundation for various applications like traffic scene
understanding~\cite{cordts2016cityscapes,badrinarayanan2017segnet}, medical image
analysis~\cite{ronneberger2015unet,hu2025betafft}, and aerial image
interpretation~\cite{yao2022scale}.
In-context segmentation (ICS) enables segmenting arbitrary
concepts based on a reference image and its corresponding mask annotation~\cite{wang2023painter,wang2023seggpt,cuttano2026insid3}.
The  annotation of the reference image can specify an object category, an object
part, or a particular instance, enabling semantic, part, and personalized
segmentation.
This flexibility makes ICS particularly valuable  in applications where the target concept or
desired segmentation granularity varies according to user requirements.

Existing ICS methods can be mainly divided into  two paradigms, including training-based and
training-free approaches. Training-based approaches usually train a segmentation model or decoder using the set of annotated reference-target image pairs. For instance, SegIC~\cite{meng2024segic} trains a lightweight mask decoder based on the strong emergent correspondences of reference and target images captured by frozen vision foundation model~\cite{oquab2024dinov2,zhang2023twofeatures}. DiffewS~\cite{zhu2024diffews} fine-tunes a latent diffusion model~\cite{rombach2022ldm} and employs key-value fusion in self-attention to transfer reference information for target mask prediction. However, these approaches require additional mask supervision and may exhibit limited generalization to the data beyond the training distribution.

In contrast, training-free approaches leverage the powerful feature representation within vision foundation models for in-context segmentation~\cite{espinosa2025notime}. To improve segmentation quality,  representative methods usually introduce additional segmentor such as SAM~\cite{kirillov2023sam}, or incorporate complex clustering and aggregation pipeline. Specifically, GF-SAM~\cite{zhang2024gfsam} first generates some point prompts on the reference and target features, and then employs SAM to generate the target masks. INSID3~\cite{cuttano2026insid3} first partitions the
target image into regions via agglomerative feature clustering, followed by selective aggregation to generate the final mask. Despite their success, these approaches usually suffer from relatively slow inference speed or cumbersome processing. Moreover, their segmentation performance can be sensitive to the quality of point prompts or clustering results.

To address these issues, we propose EQ-ICS, an efficient and high-quality training-free framework for in-context segmentation, which aims to minimize reliance on computationally intensive segmentation model or complex processing pipeline by efficiently leveraging the intrinsic features and attentions of DINOv3 within both reference and target images. Our EQ-ICS comprises three modules: reference-target dual-branch contrast (RefDC),
reference-guided attention propagation (RefAP), and target-similarity foreground
recovery (TarFR). RefDC and RefAP jointly exploit the information within reference image to improve target mask prediction. Specifically, RefDC regulates the generation of initial target mask logits using patch-level contrast and global-level contrast between reference and target features.
RefAP selects most effective attention heads to refine the initial mask logits based on their performance on occluded reference mask.  Unlike RefDC and RefAP, TarFR exploits patch-level similarities within the target image to recover foreground patches mistakenly classified as background when they exhibit higher similarity to foreground  than that to background. We perform the experiments on various datasets covering one-shot semantic, part, and personalized segmentation tasks, significantly demonstrating the effectiveness and efficiency of our proposed method. The main contributions and merits of this work are summarized as follows:
\begin{itemize}
\item  We propose EQ-ICS, a simple yet effective training-free framework for in-context segmentation. By fully exploiting the intrinsic features and attentions of DINOv3, EQ-ICS minimizes the reliance on computationally intensive or complex processing, achieving efficient and high-quality segmentation.

\item  We introduce RefDC and RefAP to effectively exploit reference image information. RefDC adaptively generates initial mask logits by foreground-background dual-branch contrast, while RefAP dynamically selects the most effective attention heads to refine mask logits.

\item  We develop TarFR to exploit intra-target similarities for foreground recovery based on their similarities to foreground and background.

\item  Our method achieves superior performance across nine datasets. For instance, as shown in Fig. 1, our method achieves the best accuracy-efficiency trade-off on both LVIS-92$^i$ and PACO~\cite{liu2024matcher}. Compared to INSID3 \cite{cuttano2026insid3}, our EQ-ICS achieves 3.8\% better in terms of mIoU on LVIS-92$^i$ while being 2.94$\times$ faster on LVIS-92$^i$.
\end{itemize}

\section{Related Work}
\label{sec:related_work}

\subsection{In-Context Segmentation}
\label{sec:related_ics}
In-context segmentation (ICS) aims to segment a target image based on an annotated reference image~\cite{bar2022visualprompting,sun2024vrpsam}, which is inspired by the in-context learning paradigm of large language models~\cite{brown2020fewshot,chowdhery2023palm,ouyang2022instructgpt,touvron2023llama}. ICS is related to but differs from few-shot segmentation, which typically involves training on 
base classes and testing on novel classes~\cite{shaban2017oslsm,wang2019panet,tian2022pfenet,hong2022vat,lang2022bam}. Instead, ICS aims 
to segment arbitrary concepts specified by reference annotations, enabling semantic, part, and personalized segmentation~\cite{wang2023seggpt}.

\begin{figure*}[t]
\centering
\includegraphics[width=\textwidth]{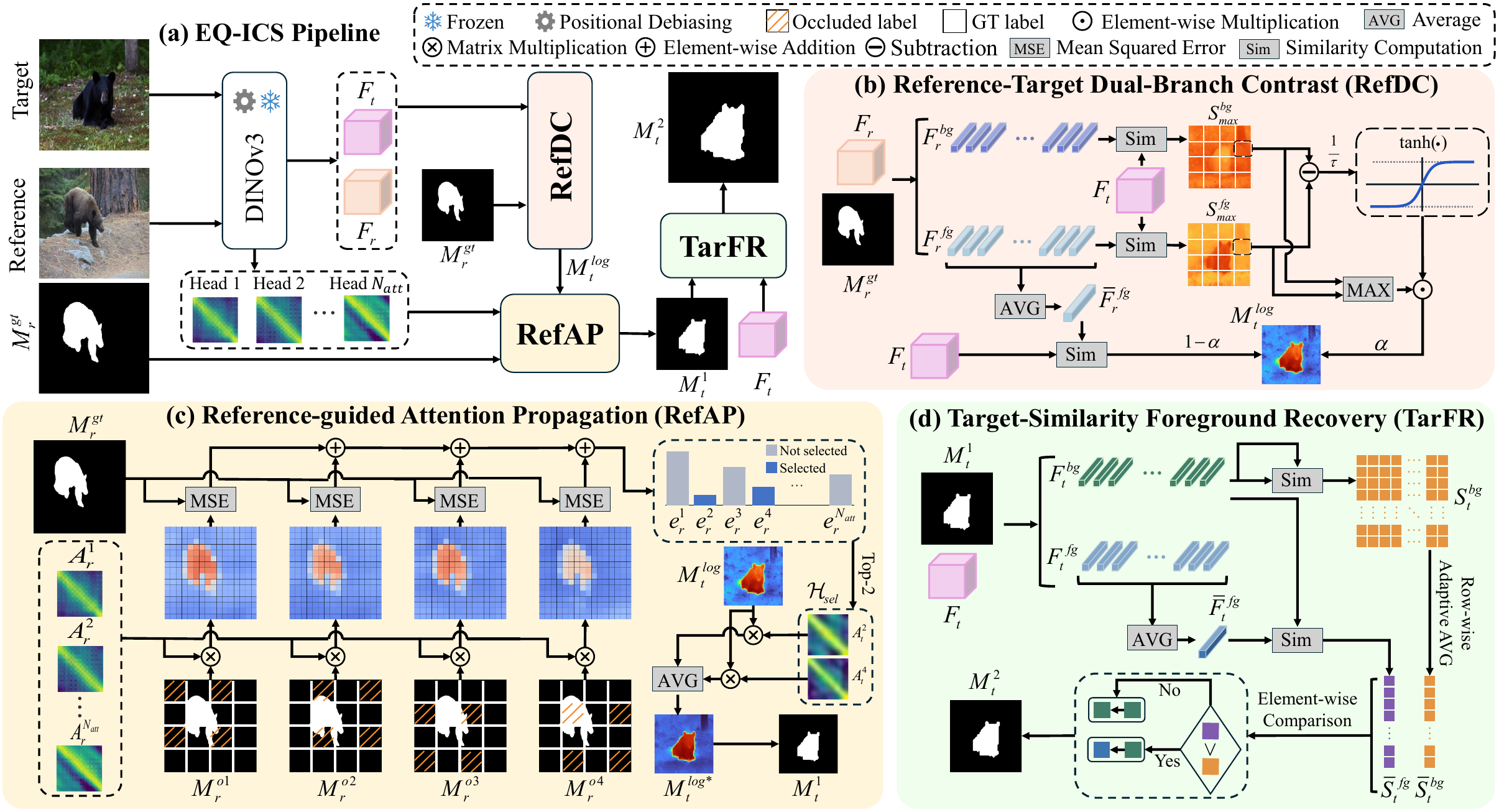}
\caption{\textbf{Details of our proposed method EQ-ICS.} In (a), we present the overall architecture, including three new components: reference-target dual-branch contrast (RefDC), reference-guided attention propagation (RefAP), and target-similarity foreground recovery (TarFR). We first employ RefDC in (b) to generate target mask logits by fusing dual-branch contrast information, then improves target mask logits and generate initial target mask using dynamically selected attention heads as in (c), and finally generate the final target mask by recovering some foreground patches misclassified as background in (d).}
\label{fig:framework_overview}
\end{figure*}

Existing ICS approaches can mainly be divided into training-based and training-free
approaches. Training-based approaches usually train a segmentor or decoder based on both annotated reference and target images~\cite{gao2025iris,wang2025ldis}. SegIC~\cite{meng2024segic} trains a lightweight mask decoder based on a frozen visual encoder, conditioning mask prediction on
annotated reference image. SINE~\cite{liu2024sine} introduces an in-context interaction module to exploit the information within reference image, and employs a matching
transformer decoder to perform various segmentation tasks.
DiffewS~\cite{zhu2024diffews} adapts a latent diffusion model~\cite{rombach2022ldm} and
injects reference information into target features using attention-based fusion.

In contrast, training-free approaches rely on additional pre-trained segmentation models to avoid  re-training~\cite{espinosa2025notime}.
PerSAM~\cite{zhang2024persam} personalizes the Segment Anything Model
(SAM) \cite{kirillov2023sam} using reference-derived location priors, target-guided attention,
semantic prompting, and cascaded mask refinement.
Matcher~\cite{liu2024matcher} first employs bidirectional
feature matching and robust prompt sampler to generate candidate masks, and then gets the final mask using instance-level matching.
GF-SAM~\cite{zhang2024gfsam} uses positive-negative alignment for
point selection and point-mask graph to align segmentation
granularity.
PR-MaGIC~\cite{lee2026prmagic} refines the prompts through mask-decoder gradient flow.
CG-ICS~\cite{chen2026cgics} combines MLLM-derived textual concepts
with visual exemplars to guide frozen SAM3~\cite{carion2025sam3}, improving robustness
to reference selection.
Recently, INSID3~\cite{cuttano2026insid3}  explores abandoning the heavy segmentation model. Specifically,
INSID3 first divides the target features into different clusters, then selects a seed cluster, and finally aggregates the related clusters to generate the target mask. Its entire pipeline is complex.

\subsection{Vision Foundation Models}
\label{sec:related_foundation}
Due to pre-training on large-scale dataset, vision foundation models show strong feature representation and generalization ability~\cite{ericsson2021transfer,oquab2024dinov2,simeoni2025dinov3}. 
DINO~\cite{caron2021dino} learns transferable representations through
self-distillation without labels, capturing semantic information for segmentation~\cite{hamilton2022stego}.
DINOv2~\cite{oquab2024dinov2} scales self-supervised learning with
curated data and larger models.
DINOv3~\cite{simeoni2025dinov3} uses Gram anchoring to preserve dense
feature quality during training, supporting semantic
correspondence estimation. In contrast to self-supervised models,
the series of SAM~\cite{kirillov2023sam,Ravi2024sam2,carion2025sam3} learn promptable segmentation through
large-scale mask supervision training, supporting prompts such as point, box, mask, and text prompts and exhibiting superior segmentation performance.

\section{Method}
\label{sec:method}

In this section, we introduce EQ-ICS, a simple yet effective framework for training-free in-context segmentation. Fig. \ref{fig:framework_overview}(a) illustrates the overall architecture of our EQ-ICS, which has three key components: reference-target dual-branch contrast (RefDC), reference-guided attention propagation (RefAP), and target-similarity foreground recovery (TarFR). Given the reference and target images, we first take frozen DINOv3 with positional debiasing to extract their respective features $F_r$ and $F_t$. Then, RefDC generates initial target mask logits $M_{t}^{log}$ from these two features and the reference ground-truth mask $M_r^{gt}$. Afterwards, RefAP improves the target mask logits $M_{t}^{log}$ using dynamically selected attention heads and produces an initial binary target mask $M_{t}^{1}$.  Finally, TarFR  recovers some foreground patches misclassified as background to generate the final target mask  $M_{t}^{2}$.

\subsection{Reference-Target Dual-Branch Contrast}
\label{sec:csc}

In in-context segmentation, one key is to leverage the contrastive similarity between the reference and target features to generate target mask logits.  To fully exploit the local-global correspondences between reference and target, we introduce reference-target dual-branch contrast (RefDC), including patch-level contrast branch and global-level contrast branch. The patch-level contrast branch first generates patch-level maximum similarity maps to both reference foreground patches and background patches, and adaptively generates target mask logits using the relative and absolute information between these two similarity maps. The global-level contrast branch generates the target mask logits using the average similarity map to the reference foreground patches. Finally, we perform the weighted fusion of these two mask logits as the output target mask logits. 

\noindent{\textbf{Patch-Level Contrast Branch:}} As in Fig. \ref{fig:framework_overview}(b), given the reference features $F_r$ and the corresponding mask $M_r^{gt}$, we obtain the features of the reference foreground and background patches, represented as  $F_r^{fg}\in \mathbb{R}^{N_r^{fg}\times C}$ and $F_r^{bg}\in \mathbb{R}^{N_r^{bg}\times C}$, respectively. Here, $N_r^{fg}, N_r^{bg}$  denote the numbers of reference foreground and  background patches, and $C$ is the number of feature channels. Then, we calculate the patch-level contrastive similarity map between target patches and reference foreground/background patches as
\begin{equation}
S_{tr}^{fg} = F_t (F_r^{fg})^\top,~~
S_{tr}^{bg} = F_t (F_r^{bg})^\top,
\end{equation}
where $S_{tr}^{fg} \in \mathbb{R}^{N_t \times N_r^{fg}}$ and $S_{tr}^{bg} \in \mathbb{R}^{N_t \times N_r^{bg}}$ represent the similarity maps to the reference foreground and background patches, respectively. Here, $N_t$ is the number of target patches. Afterwards, we perform the maximum operation on these two similarity maps to select the maximum response value for each target patch, which is written as
\begin{equation}
S_{max}^{fg} = \max_j S_{tr}^{fg}(:,j),~~
S_{max}^{bg} = \max_j S_{tr}^{bg}(:,j),
\end{equation}
where $S_{max}^{fg}$ and $S_{max}^{bg}$ are patch-level maximum similarity maps to reference foreground patches and reference background patches, which can be reshaped as $S_{max}^{fg} \in \mathbb{R}^{H_t \times W_t}$ and $S_{max}^{bg} \in \mathbb{R}^{H_t \times W_t}$. Here, $H_t, W_t$ are the height and width of the target feature map, and $N_t=H_t\times W_t$.

A straightforward approach to generate target mask logits is using  foreground similarity map $S_{max}^{fg}$ or the difference between $S_{max}^{fg}$ and $S_{max}^{bg}$. However, the former ignores reference background information, while the latter overlooks absolute similarity magnitude information, potentially producing unreliable predictions. Thus, we propose a magnitude-difference-aware contrastive scoring strategy to generate target mask logits $M_{t}^{log1}\in \mathbb{R}^{H_t\times W_t}$ as
\begin{equation}
M_{t}^{log1} = \max(S_{max}^{fg},S_{max}^{bg})\odot \tanh(\frac{S_{max}^{fg}-S_{max}^{bg}}{\tau}),
\end{equation}
where $\odot$ represents element-wise multiplication, and $\tau$ is a temperature factor. By jointly considering relative similarity contrast and absolute similarity magnitude, our strategy can generate more reliable target mask logits.

\noindent{\textbf{Global-Level Contrast Branch:}} This branch calculates target mask logits according to the average similarity to the reference foreground patches, similar to \cite{cuttano2026insid3}. Specifically, we first generate averaged foreground features $\bar{F}_r^{fg}\in \mathbb{R}^{1\times C}$, and then calculate the mask logits as $M_{t}^{log2} = F_t (\bar{F}_r^{fg})^\top$, which can be reshaped as $M_{t}^{log2} \in \mathbb{R}^{H_t\times W_t}$.

\noindent{\textbf{Weighted Fusion:}} Finally, we fuse two generated mask logits as 
\begin{equation}
M_t^{log}=\alpha M_{t}^{log1}+(1-\alpha)M_{t}^{log2},
\end{equation}
where $\alpha$ controls the weights of different branches.

\subsection{Reference-guided Attention Propagation}
\label{sec:rhs}

In addition to reference-target feature correspondences, we further exploit propagating the attention information within the target image to improve the target mask logits. However, it can not maintain that all attention heads in DINOv3 are effective for improving mask logtis of a given target image during propagation. To address this issue, we introduce reference-guided attention propagation (RefAP). RefAP first employs reference-guided head selection to identify the most effective attention heads based on their performance on occluded reference masks, followed by attention-based propagation to improve the target mask logits and generate the initial target masks.

\noindent{\textbf{Reference-guided Head Selection:}} For attention head selection, we first employ different attention heads to propagate labels in the occluded reference mask, then calculate the prediction error for these occluded patches, and finally select several attention heads having minimum prediction errors to propagate mask logits of the current target image.

As in Fig. \ref{fig:framework_overview}(c), given the reference mask $M_r^{gt}$, we divide it into $N_b \times N_b$ blocks, each containing multiple patches. For simplicity, in $M_r^{gt}$, we assign 1 to foreground, and -1 to background. Then, we group each non-overlapping $2 \times 2$ neighboring blocks and occlude one block at the same relative position across all groups at a time, resulting in four complementary occluded masks $M_r^{o1},M_r^{o2},M_r^{o3},M_r^{o4} \in \mathbb{R}^{H_r\times W_r}$. Each occluded mask contains three distinct values: -1 for background, 1 for foreground, and 0 for occlusion. Afterwards, we employ attention heads at the last layer of DINOv3 to refine these occluded masks as
\begin{equation}
M_r^{i,h}=A_r^h M_r^{oi}, i=1,...,4,~h=1,...,N_{att},
\end{equation}
where $N_{att}$ is the number of attention heads, $A_r^h$ corresponds to self-similarity map of reference image at attention head $h$, and $M_r^{i,h}$ represents the prediction obtained by propagating occluded mask $i$ through attention head $h$. By comparing the propagated reference masks and ground-truth masks, we can calculate the prediction error  using mean squared error (MSE) as
\begin{equation}
e_r^{i,h}=\sum_{c\in\{\mathrm fg,\mathrm bg\}}
\frac{1}{|\mathcal N^c|}
\sum_{j\in\mathcal N^c}(M_r^{i,h}(j)-M_r^{gt}(j))^2,
\end{equation}
where  
$\mathcal N^{fg}$ and $\mathcal N^{bg}$ represent the occluded patch sets of reference foreground and background, respectively. As a result, we generate final prediction error of each attention head by adding the prediction errors under different occlusion patterns as $e_r^{h}=\sum_{i=1}^{4} e_r^{i,h}$.
Among these attention heads, we select top-$k$ attention heads with minimum prediction errors, where we denote the indices of selected attention heads as $\mathcal{H}_{sel}$.

\noindent{\textbf{Attention-based Propagation:}} We improve target mask logits $M_t^{log}$ using the set of selected attention heads $\mathcal{H}_{sel}$ to generate the propagated target mask logits $M_t^{log*}$ as
\begin{equation}
M_t^{log*}=\frac{1}{|\mathcal{H}_{sel}|}\sum_{h\in\mathcal{H}_{sel}} A_t^{h} M_t^{log},
\end{equation}
where $A_t^{h}$ corresponds to self-similarity map of target image at attention head $h$. Then, we normalize and threshold the target mask logits to generate initial binary target  mask as
\begin{equation}
M_t^{1}= \frac{M_t^{log*}-\min(M_t^{log*})}{\max(M_t^{log*})-\min(M_t^{log*})} > \theta,
\end{equation}
where $\theta$ is a threshold for binary segmentation.

\subsection{Target-Similarity Foreground Recovery}
\label{sec:sfr}

With a simple and fixed threshold, we observe that there exist some foreground regions misclassified as background in some degree. To address this issue, we propose target-similarity foreground recovery (TarFR) to recover some foreground patches misclassified as background according to  intra-target foreground and background similarities. When a background patch exhibits a higher average similarity to foreground patches than that to background patches, we re-classify this background patch as foreground.

As in Fig. \ref{fig:framework_overview}(d), we group the target features $F_t$ into the foreground features $F_t^{fg}$  and background features $F_t^{bg}$  according to the initial binary target mask $M_t^{1}$. For background patches, we first calculate their similarities $\bar{S}_t^{fg}\in \mathbb{R}^{N_t^{bg}\times 1}$  to the average foreground features as
\begin{equation}
\bar{S}_t^{fg}= F_t^{bg} (\bar{F}_t^{fg})^\top,
\end{equation}
where $\bar{F}_t^{fg} \in \mathbb{R}^{1\times C}$ is the average feature of foreground patches. Meanwhile, we calculate the patch-level similarity map $S_t^{bg} \in \mathbb{R}^{N_t^{bg}\times N_t^{bg}}$ among these background patches as
\begin{equation}
S_t^{bg}= F_t^{bg} (F_t^{bg})^\top.
\end{equation}
Afterwards, we calculate the background similarity for each background patch. Instead of simply averaging over all background similarities, 
we define $K=\min(N_t^{fg},N_t^{bg}-1)$ and perform the averaging on $K$ background patches with maximum similarities as
\begin{equation}
\bar{S}_t^{bg}=\frac{1}{K}\sum_{j=1}^{K}\widetilde{S}_t^{bg}(:,j),
\end{equation}
where $\widetilde{S}_t^{bg}$ is obtained by sorting each row of $S_t^{bg}$
in descending order after excluding diagonal self-matches. Compared to simple global averaging, it can avoid the negative impact of numerous low-similarity background patches. Finally, we re-label a background patch as foreground to generate final target  mask $M_t^2$, when its foreground similarity is larger than background similarity, written as

\begin{equation}
M_t^{2}=M_t^{1},\quad
M_t^{2}[\mathcal B]=[\bar S_t^{fg}>\bar S_t^{bg}],
\end{equation}
where $\mathcal B$ denotes the indices of background patches in the initial binary mask \(M_t^{1}\).

\begin{table*}[t]
\centering
\footnotesize
\caption{\textbf{Comparison with state-of-the-art methods.} mIoU (\%) scores are reported on nine datasets, covering one-shot semantic, part, and personalized segmentation. \textcolor{gray}{Gray} indicates the model is trained on train set of corresponding dataset. The best results are bold and second-best results are underlined. Our method achieves best average mIoU score, outperforming training-based and training-free approaches.}
\label{tab:method_comparison}
\setlength{\tabcolsep}{2.5pt}

\begin{tabularx}{\linewidth}{@{}l|cc|*{6}{c}|cc|c|c@{}}
\toprule
\multirow{2}{*}{Method} & \multirow{2}{*}{Encoder}
  & \multirow{2}{*}{\#Param}   & \multicolumn{6}{c|}{Semantic}
  & \multicolumn{2}{c|}{Part}
  & \multicolumn{1}{c|}{Personalized}
  & \multirow{2}{*}{Avg.} \\
& & & LVIS-92$^{i}$ & COCO-20$^{i}$
  & ISIC & SUIM & iSAID & X-Ray
  & PASCAL & PACO & PerMIS & \\
\midrule
\multicolumn{13}{@{}l}{\textbf{Task-specific training:}
  \emph{Semantic + mask supervision}} \\
Painter {\scriptsize (CVPR'23)}~\cite{wang2023painter} & ViT & 354M
  & 10.5 & \textcolor{gray}{33.1} & -- & -- & -- & --
  & 30.4 & 14.1 & -- & -- \\
SegGPT {\scriptsize (ICCV'23)}~\cite{wang2023seggpt} & ViT & 354M
  & 18.6 & \textcolor{gray}{56.1} & 37.5 & 34.9
  & \textcolor{gray}{30.9} & 87.5 & 35.8 & \textcolor{gray}{13.5} & 18.7 & 37.1 \\
HSL {\scriptsize (AAAI'26)}~\cite{sun2026hsl} & ViT & 76M
  & -- & -- & 59.4 & -- & -- & 86.0
  & -- & -- & -- & -- \\
DiffewS {\scriptsize (NeurIPS'24)}~\cite{zhu2024diffews} & Stable Diffusion & 890M
  & 31.4 & \textcolor{gray}{71.3} & 27.8 & 48.9 & 47.5 & 41.6
  & 34.0 & 22.8 & 35.2 & 40.1 \\
SINE {\scriptsize (NeurIPS'24)}~\cite{liu2024sine} & DINOv2 & 373M
  & 31.2 & \textcolor{gray}{64.5} & 25.8 & 50.7 & 38.3 & 39.8
  & 36.2 & 23.3 & 42.5 & 39.1 \\
SegIC (lvis,coco) {\scriptsize (ECCV'24)}~\cite{meng2024segic} & DINOv2 & 310M
  & \textcolor{gray}{44.6} & \textcolor{gray}{76.1}
  & 25.3 & 52.5 & 46.1 & 34.5 & 39.9 & 25.9 & 51.8 & 44.1 \\
SegIC (coco) {\scriptsize (ECCV'24)}~\cite{meng2024segic} & DINOv2 & 310M
  & 35.7 & \textcolor{gray}{75.6} & 22.5 & 52.9 & 40.8 & 30.8
  & 38.6 & 25.1 & 44.9 & 40.8 \\
SANSA {\scriptsize (NeurIPS'25)}~\cite{cuttano2025sansa} & SAM2 & 250M
  & 36.2 & \textcolor{gray}{76.4} & -- & -- & -- & --
  & 40.4 & 29.2 & -- & -- \\
COSINE {\scriptsize (ICCV'25)}~\cite{liu2025cosine} & DINOv2 + CLIP & 680M
  & 35.2 & -- & -- & -- & -- & --
  & -- & -- & -- & -- \\
UNICL-SAM {\scriptsize (CVPR'25)}~\cite{sheng2025uniclsam} & DINOv2 + SAM & 1B
  & 34.1 & \textcolor{gray}{77.8} & -- & -- & -- & --
  & -- & -- & -- & -- \\
DC-SAM {\scriptsize (TPAMI'26)}~\cite{qi2026dcsam} & DINOv2 + SAM & 730M
  & -- & \textcolor{gray}{62.0} & -- & -- & -- & --
  & -- & -- & -- & -- \\
\midrule
\multicolumn{13}{@{}l}{\textbf{Training free:}
  \emph{Mask-supervised pre-training}} \\
PerSAM {\scriptsize (ICLR'24)}~\cite{zhang2024persam} & SAM & 640M
  & 11.5 & 23.0 & 23.9 & 28.7 & 19.2 & 31.7
  & 32.5 & 22.5 & 48.6 & 26.8 \\
Matcher {\scriptsize (ICLR'24)}~\cite{liu2024matcher} & DINOv2 + SAM & 945M
  & 33.0 & 52.7 & 38.6 & 44.1 & 33.3 & 70.8
  & 42.9 & 34.7 & 63.8 & 46.0 \\
GF-SAM {\scriptsize (NeurIPS'24)}~\cite{zhang2024gfsam} & DINOv2 + SAM & 945M
  & 35.2 & 58.7 & 48.7 & 53.1 & 47.1 & 51.0
  & 44.5 & 36.3 & 54.1 & 47.6 \\
GF-SAM {\scriptsize (NeurIPS'24)}~\cite{zhang2024gfsam} & DINOv3 + SAM & 945M
  & 31.8 & 54.8 & 50.9 & 50.5 & 46.7 & 56.1
  & 44.9 & 34.4 & 52.6 & 47.0 \\
\midrule
\multicolumn{13}{@{}l}{\textbf{Training free:}
  \emph{Unsupervised pre-training}} \\
FoRIS {\scriptsize (arXiv'26)}~\cite{hu2026foris} & DINOv3 & 304M
  & \underline{42.8} & \underline{60.9} & \textbf{62.9}
  & \underline{59.1} & \underline{53.6} & \underline{87.6}
  & \underline{55.8} & \underline{42.3} & 64.3
  & \underline{58.8} \\
RSRM {\scriptsize (ECCV'26)}~\cite{sun2026rsrm} & DINOv3 & 304M
  & -- & -- & 55.7 & -- & -- & 85.4
  & -- & -- & -- & -- \\
INSID3 {\scriptsize (CVPR'26)}~\cite{cuttano2026insid3} & DINOv3 & 304M
  & 41.8 & 57.6 & 54.4 & 54.9 & 52.1 & 78.8
  & 50.5 & 38.7 & \textbf{67.0} & 55.1 \\
\textbf{EQ-ICS (Ours)} & \textbf{DINOv3} & \textbf{304M}
  & \textbf{45.6} & \textbf{61.1} & \underline{61.8}
  & \textbf{60.2} & \textbf{55.6} & \textbf{88.7}
  & \textbf{57.6} & \textbf{44.4} & \underline{65.0} & \textbf{60.0} \\
\bottomrule
\end{tabularx}%

\end{table*}

\section{Experiments}
\label{sec:experiments}

\subsection{Datasets and Implementation Details}
\label{sec:experimental_setup}

\noindent\textbf{Datasets and Evaluation Metric.}
Following~\cite{cuttano2026insid3}, we evaluate our method EQ-ICS on nine in-context segmentation datasets, covering semantic, part, and personalized segmentation. Semantic segmentation aims to segment target image based on the object category specified by the reference mask. The related datasets include 
LVIS-92$^{i}$~\cite{liu2024matcher} and COCO-20$^{i}$~\cite{nguyen2019feature} for natural scene,
ISIC~\cite{codella2019isic} for skin lesion,
SUIM~\cite{islam2020suim} for underwater scene,
iSAID~\cite{yao2022scale} for aerial scene,
and X-Ray~\cite{candemir2014lung,jaeger2014tuberculosis} for lung segmentation. Part segmentation identifies the object part mask in target image according to reference part mask. The datasets include PASCAL-Part and PACO-Part benchmarks~\cite{liu2024matcher}, denoted as PASCAL and PACO.
Personalized segmentation aims to segment the instance of same identity 
specified by the reference image, for which we use the dataset PerMIS~\cite{samuel2024waldo}.
For these datasets, we follow one-shot evaluation rule as in \cite{cuttano2026insid3,wang2023seggpt,liu2024matcher,meng2024segic}, and report mean intersection over union (mIoU) to evaluate segmentation quality.

\noindent\textbf{Implementation details.}
We use a frozen DINOv3-L/16 encoder~\cite{simeoni2025dinov3} with
$1024\times1024$ inputs and 500 positional-debiasing components,
following INSID3~\cite{cuttano2026insid3}. In addition, we report some faster versions of our EQ-ICS in Fig. \ref{fig:accuracy_efficiency} by using the inputs of $720\times720$ and  $896\times896$ pixels.
we set the temperature factor $\tau$ as 0.05, the weight $\alpha$ as 0.3, the threshold $\theta$ as 0.7, and the number $k$ as 2.  We present the algorithm details of our method in Supplementary Material.

\subsection{Comparison With Other Methods}
\label{sec:method_comparison}

\noindent\textbf{Overall Comparison.} Table \ref{tab:method_comparison} reports the results on nine segmentation datasets. Our method achieves the highest average mIoU score of 60.0\% on nine datasets, outperforming both training-based and training-free approaches. Specifically, our method outperforms training-based SegIC \cite{meng2024segic} and training-free INSID3 \cite{cuttano2026insid3} by 15.9\% and 4.9\%, respectively. Moreover, our method is better than SAM-based approaches like PerSAM \cite{zhang2024persam} and GF-SAM \cite{zhang2024gfsam}. Specifically, our method outperforms GF-SAM by 12.4\%.

\noindent\textbf{Semantic Segmentation.} Among these training-free approaches, our method achieves superior performance across these datasets, ranking first on five datasets and second on one dataset. For instance, our method has the mIoU scores of 45.6\% and 61.1\% on LVIS-92$^{i}$ and COCO-20$^{i}$, outperforming the training-free approaches INSID3 \cite{cuttano2026insid3} by 3.8\% and 3.5\%, respectively. It notes that, some training-based approaches, such as SegIC \cite{meng2024segic} and DiffewS \cite{zhu2024diffews}, have better performance on COCO-20$^{i}$, due to the training on  COCO dataset. However, they exhibit worse performance when directly adapted to other unseen datasets, due to poor generalization on out-of-distribution data.

\begin{table}[t]
\centering
\footnotesize
\caption{\textbf{Computational analysis on LVIS-92$^{i}$.}
In (a), we compare inference time of INSID3 \cite{cuttano2026insid3} and our EQ-ICS using the input size of 1024$\times$1024 pixels. Modules 1-3 in INSID3 are similarity computation and cluster scoring, clustering, and CRF refinement. Modules 1-3  in our EQ-ICS are RefDC, RefAP, and TarFR, which are efficient. In (b), we show the results of EQ-ICS at different inputs. With smaller inputs, EQ-ICS is still better and faster.}
\label{tab:resolution_analysis}
\label{tab:lvis_component_runtime}
\setlength{\tabcolsep}{3.9pt}
\begin{tabularx}{\linewidth}{l|ccccc}
\toprule
\multicolumn{6}{@{}l@{}}{\emph{(a) Inference time (ms) comparison with INSID3 at 1024px:}} \\

Component & Encoder
 & Module 1 & Module 2 & Module 3 & Total \\
\midrule
INSID3 \cite{cuttano2026insid3} & 224.6 & 22.6 & 369.7 & 95.8 & 712.7 \\
\textbf{EQ-ICS (Ours)} & 224.6 & \textbf{2.8} & \textbf{13.1} & \textbf{2.3} & \textbf{242.8} \\
\midrule
\midrule
\multicolumn{6}{@{}l@{}}{\emph{(b) Inference time and mIoU under different inputs of our EQ-ICS:}} \\
Resolution & 576px & 720px & 896px & 1024px  & 1440px \\
\midrule
mIoU (\%, $\uparrow$) & 40.1 & 42.6 & 44.4 & 45.6 & 46.6 \\
Time (ms, $\downarrow$) & 85.2 & 118.0 & 178.5 & 242.8 & 576.2 \\
\bottomrule
\end{tabularx}
\end{table}

\noindent\textbf{Part Segmentation.} Our method achieves best performance  on PASCAL and  PACO, which has mIoU scores of 57.6\% and 44.4\%, respectively. On PASCAL, it outperforms training-based SegIC \cite{meng2024segic} and training-free INSID3 \cite{cuttano2026insid3} by 17.7\% and 7.1\%. On PACO, it outperforms SAM-based Matcher \cite{liu2024matcher} and GF-SAM \cite{zhang2024gfsam} by 9.7\% and 8.1\%.

\noindent\textbf{Personalized Segmentation.} 
Our method achieves the promising mIoU score of 65.0\% and ranks second on personalized segmentation dataset PerMIS. Compared to SAM-based Matcher \cite{liu2024matcher} and GF-SAM \cite{zhang2024gfsam}, our method is 1.2\%  and 10.9\% better in terms of mIoU.

\noindent\textbf{Computational Analysis.}  Table \ref{tab:resolution_analysis} further present efficiency analysis on LVIS-92$^i$. In (a), we first compare inference time of INSID3 \cite{cuttano2026insid3} and our method at 1024$\times$1024 pixels. 
Specifically, our three modules require 2.8 ms, 13.1 ms , and 2.3 ms, while three modules in INSID3 require 22.6 ms, 369.7 ms, and 95.8 ms.
In total, our three modules require 18.2 ms, while three modules require 488.1 ms. Namely, our three modules are 26.82$\times$ faster. When considering visual encoder, our method is 2.94$\times$ faster. In (b), we show inference time and mIoU scores of our method under different input sizes, where we can employ different input sizes according to our application requirement. Even using the smaller input size (720$\times$720 pixels), our method has the mIoU score of 42.6\% and the inference time of 118.0 ms. Compared to  INSID3 \cite{cuttano2026insid3} (41.8\% mIoU, 712.7 ms), our method under 720px is 0.8\% better and 6.04$\times$ faster. 

\subsection{Ablation Study}
\label{sec:ablation}
Here we perform ablation study to show the effectiveness of our proposed modules on four typical semantic segmentation datasets, including LVIS, COCO, ISIC, and SUIM.

\begin{table}[t]
\centering
\footnotesize
\caption{\textbf{Impact of integrating different modules.}  Our proposed modules include reference-target dual-branch contrast (RefDC), reference-guided attention propagation (RefAP), and target-similarity foreground recovery (TarFR).}
\label{tab:module_ablation}
\setlength{\tabcolsep}{5pt}

\begin{tabularx}{\linewidth}{ccc|cccc|c}
\toprule
RefDC & RefAP & TarFR & LVIS & COCO & ISIC & SUIM & Avg. \\
\midrule
   &   &   & 38.2 & 52.0 & 52.4 & 44.0 & 46.6 \\
$\checkmark$ &   &    & 44.1 & 56.0 & 55.4 & 53.1 & 52.1 \\
$\checkmark$ & $\checkmark$ &    & 44.9 & 59.7 & 60.1 & 58.2 & 55.7 \\
$\checkmark$ & $\checkmark$ & $\checkmark$  & \textbf{45.6} & \textbf{61.1} & \textbf{61.8} & \textbf{60.2} & \textbf{57.2} \\
\bottomrule
\end{tabularx}
\end{table}

\noindent\textbf{Impact of Component Integration.} Table \ref{tab:module_ablation} shows the results of integrating our components into the baseline. The baseline first calculates the cosine similarity map between the average reference foreground features and the features of target image to generate target mask logits, and then binarizes target mask logits to generate target segmentation mask.  The baseline has the mIoU scores of 38.2\%, 52.0\%, 52.4\%, and 44.0\% on LVIS, COCO, ISIC, and SUIM. When using our RefDC to generate target mask logits, it achieves the mIoU scores of 44.1\%, 56.0\%, 55.4\%, and 53.1\% on LVIS, COCO, ISIC, and SUIM, stably outperforming the baseline. When further integrating RefAP, it outperforms the baseline by 6.7\%, 7.7\%, 7.7\%, and 14.2\% on these four datasets. Finally, by combining all three modules, our method has the best performance on all four datasets, outperforming the baseline by 7.4\%, 9.1\%, 9.4\%, and 16.2\%

\begin{table}[t]
\centering
\footnotesize
\caption{\textbf{Ablation study on RefDC.} We show the impact of different branches in top part. Further, we give the impact of different designs of patch-level contrast branch in bottom part.}
\label{tab:pcf_ablation}
\setlength{\tabcolsep}{6pt}

\begin{tabularx}{\linewidth}{l|cccc|c}
\toprule
Method & LVIS & COCO & ISIC & SUIM & Avg. \\
\midrule

\multicolumn{6}{@{}l@{}}{\emph{Impact of different branches:}} \\
(a) Global-level branch
  & 39.3 & 57.4 & 54.1 & 50.6 & 50.4 \\
(b) Patch-level branch
  & 36.8 & 54.3 & 59.4 & 58.0 & 52.1 \\
\cmidrule(l{0.5em}r{0.5em}){1-6}
\multicolumn{6}{@{}l@{}}{\emph{Different designs in patch-level branch}}\\
(c) $S_{max}^{fg}$
  & 39.5 & 57.1 & 52.9 & 48.4 & 49.5 \\
(d)  $S_{max}^{fg}-S_{max}^{bg}$ 
  & 40.9 & 59.6 & 57.3 & 57.6 & 53.9 \\
(e) $\max$
  & 35.1 & 52.8 & 52.5 & 38.5 & 44.7 \\
(f) $\tanh$
  & 43.1 & 58.4 & 61.6 & \textbf{60.3} & 55.8 \\
(g) $\max \odot \tanh$
  & \textbf{45.6} & \textbf{61.1} & \textbf{61.8} & 60.2 & \textbf{57.2} \\
\bottomrule
\end{tabularx}
\end{table}

\noindent\textbf{Ablation study on RefDC.} Table \ref{tab:pcf_ablation} presents a detailed ablation study on reference-target dual-branch contrast. \textit{(i)} First, we show the impact of  only patch-level contrast and  global-level contrast. Only global-level contrast branch (a) has 39.3\%, 57.4\%, 54.1\%, and 50.6\% on these four datasets respectively. Only patch-level contrast branch (b) achieves 36.8\%, 54.3\%, 59.4\%, and 58.0\% on four datasets. Namely, compared to global-level contrast, patch-level contrast can present better segmentation. Further, by combining these branch together (g), it has best segmentation performance, demonstrating the complementary of these two branches. \textit{(ii)} Second, we show the impact of different designs in patch-level contrast branch. As in Sec. 3.1, we introduce a magnitude-difference-aware scoring strategy ($\max \odot  \tanh$ in (g)), instead of the similarity map of foreground ($S_{max}^{fg}$ in (c)) or the difference of foreground and background similarity maps ($S_{max}^{fg}-S_{max}^{bg}$ in (d)), to generate target mask logits. Our magnitude-difference-aware scoring strategy significantly outperforms these three strategies. For instance, it outperforms the difference strategy (d) by 4.7\%, 1.5\%, 4.5\%, and 2.6\% on these four datasets. We also show the impact of two items in our strategy (e,f), demonstrating the importance and complementary of these two items.

\begin{table}[t]
\centering
\footnotesize
\caption{\textbf{Ablation study on RefAP.} Here we compare the impact of using all attention heads, fixed top-2 attention heads, and our dynamic top-2 attention heads to propagate target mask logits.}
\label{tab:ash_ablation}
\setlength{\tabcolsep}{7.5pt}

\begin{tabularx}{\linewidth}{l|cccc|c}
\toprule
Method & LVIS & COCO & ISIC & SUIM & Avg. \\
\midrule
(a) None & \textbf{45.7} & 59.3 & 58.7 & 57.1 & 55.2 \\
(b) All 16 heads & 41.8 & 60.3 & 60.4 & 59.4 & 55.5 \\
(c) Fixed Top-2 & 42.5 & 60.9 & 60.6 & 59.4 & 55.8 \\
(d) Dynamic Top-2 & 45.6 & \textbf{61.1} & \textbf{61.8} & \textbf{60.2} & \textbf{57.2} \\
\bottomrule
\end{tabularx}
\end{table}

\noindent\textbf{Ablation study on RefAP.} Table \ref{tab:ash_ablation} shows the 
effectiveness of our reference-guided attention propagation (RefAP). In our RefAP, 
the key is to select attention heads to propagate target mask logits. Here we compare 
our dynamic top-$k$ strategy with using all attention head  and fixed top-$k$ strategy (b, c). In fixed top-2 strategy (c), we evaluate all
possible head pairs on 2,000 selected COCO training images,
and select the pair with highest mIoU; then, we fix the selected head pair and employ this head pair for all datasets.
Our dynamic top-2 strategy (d) has best average  
performance on four datasets, demonstrating that it is very useful to use  reference-guided attention heads to improve mask logits.

\begin{table}[t]
\centering
\footnotesize
\caption{\textbf{Ablation study on TarFR.} Here we show the impact of different strategies to calculate the average similarity to foreground and background region in our TarFR.}
\label{tab:srf_ablation}
\setlength{\tabcolsep}{5pt}

\begin{tabularx}{\linewidth}{@{}l|cccc|c}
\toprule
Method & LVIS & COCO & ISIC & SUIM & Avg. \\
\midrule
(a) None & 44.9 & 59.7 & 60.1 & 58.2 & 55.7 \\
(b) FG avg / BG avg & 19.7 & 41.7 & 60.0 & 57.1 & 44.6 \\
(c) FG max / BG max & 44.7 & 59.8 & 60.5 & 58.5 & 55.9 \\
(d) FG avg / BG adaptive avg & \textbf{45.6} & \textbf{61.1} & \textbf{61.8} & \textbf{60.2} & \textbf{57.2} \\
\bottomrule
\end{tabularx}
\end{table}

\begin{figure}[t]
\centering
\footnotesize
\includegraphics[width=\linewidth]{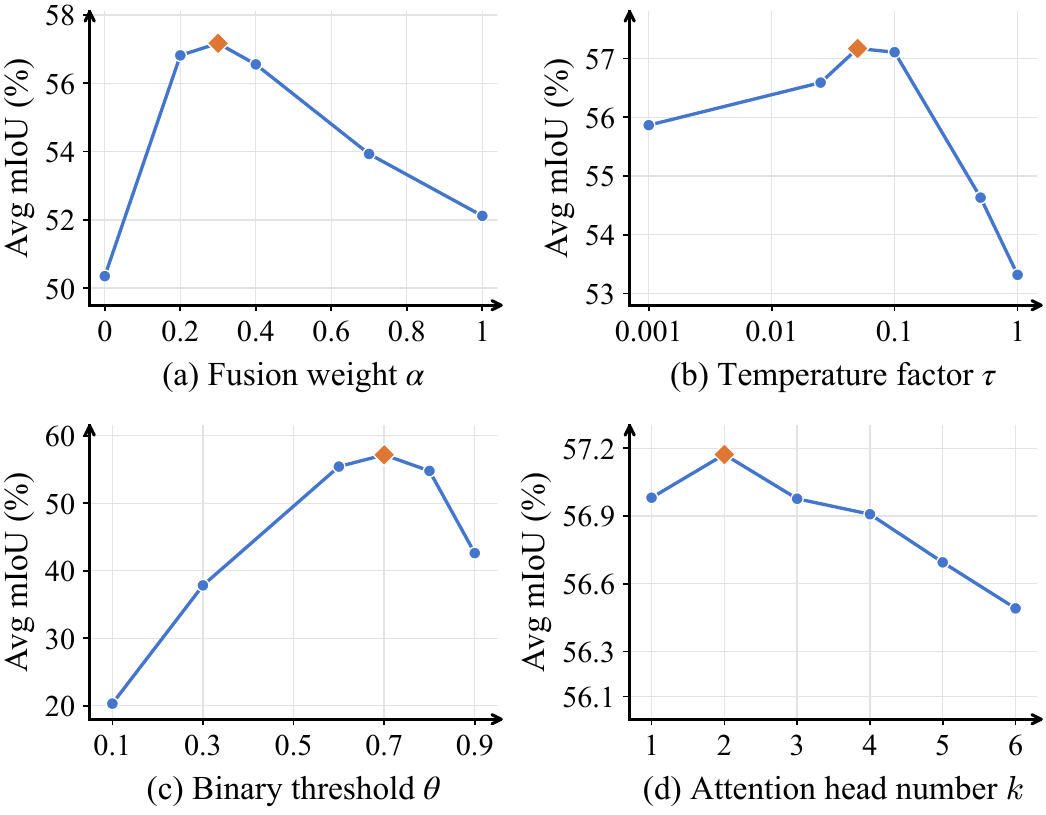}
\caption{\textbf{Hyperparameter ablations}. We plot the curves of average mIoU scores on four datasets:
LVIS, COCO, ISIC, and SUIM. In (a-b), we first give the impact of $\alpha$ and $\tau$ in RefDC. In (c-d), we further show the impact of $\theta$ and $k$ in RefAP.}
\label{fig:hparam_sensitivity}
\end{figure}

\begin{figure}[t]
\centering
\includegraphics[width=\linewidth]{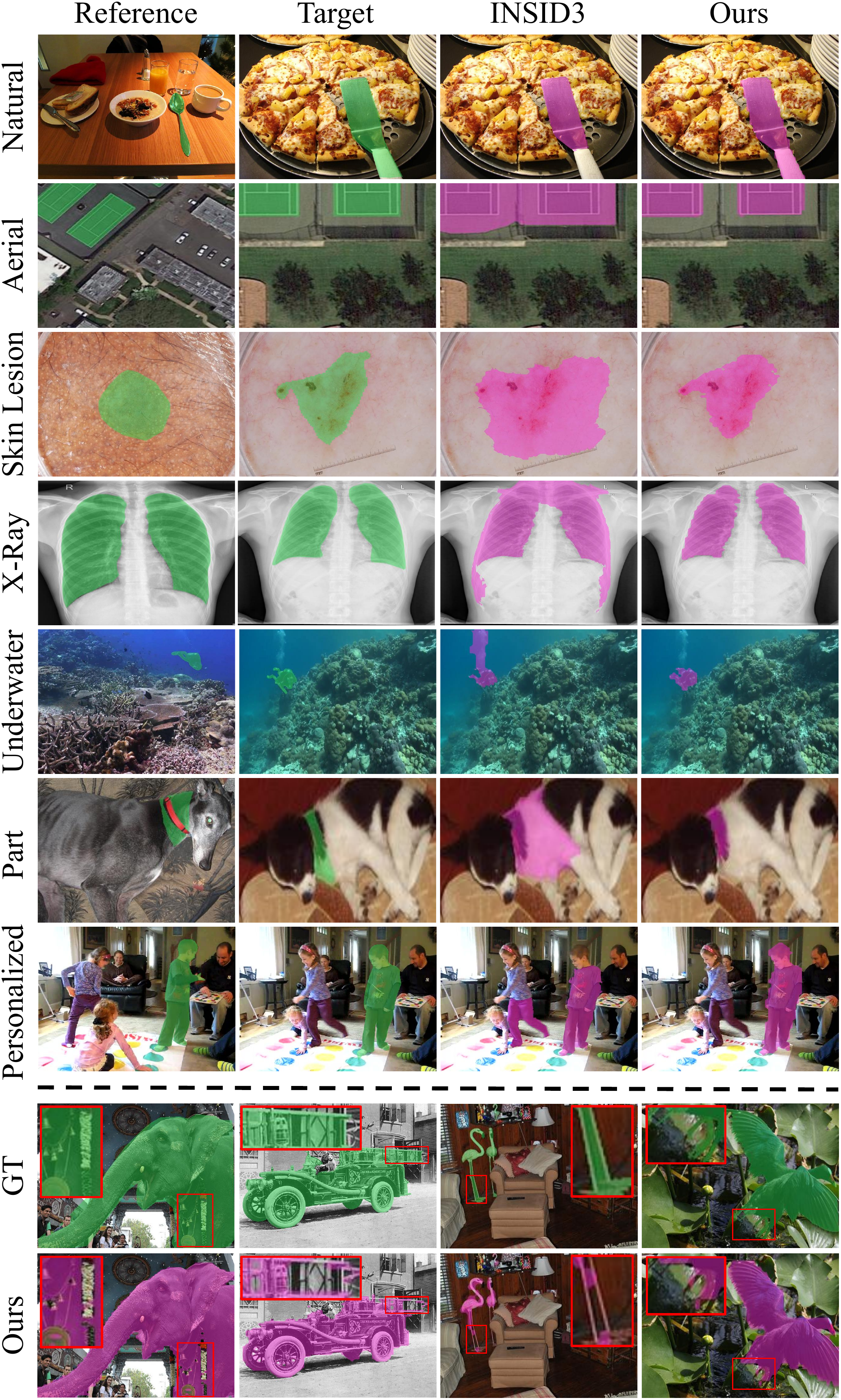}
\caption{\textbf{Qualitative results.} In top part, we show some examples of INSID3~\cite{cuttano2026insid3} and our method. Compared to INSID3, our method presents more accurate segmentation. In bottom part, we show some mismatched examples of our method compared to the ground-truth, including better segmentation or failure case.}
\label{fig:full_method_comparison}
\end{figure}

\noindent\textbf{Ablation study on TarFR.} In our TarFR, we need to compare the average similarity to target foreground and background regions before background patch recovery. Table \ref{tab:srf_ablation} shows the impact of different  strategies to calculate the average similarities. When we use average similarity on foreground and adaptive average similarity on background (d), it has the best performance. When we simply use average similarity on both foreground and background (b), it presents a very poor performance. The reason is that, there are many low-similarity background regions, which may lower the average similarity to background and result in numerous backgrounds mistakenly recovered as foreground.

\noindent{\textbf{Hyperparameter Analysis.}} 
Fig. \ref{fig:hparam_sensitivity} shows the impact of different hyper-parameters in terms of average mIoU scores on LVIS, COCO, ISIC, and SUIM. We first give the impact of hyper-parameters in RefDC, including the dual-branch weight $\alpha$ and the temperature factor $\tau$. In (a), we show the mIoU scores under different fusion weights $\alpha$. When $\alpha =0.3$, it has best performance. When $\alpha = 0$ or $\alpha = 1$, the performance becomes worse, demonstrating the effectiveness of fusing the dual-branch information. In (b), we show the mIoU scores under different temperature factors $\tau$, where it has best performance when $\tau = 0.05$.

We further show the impact of hyper-parameters in RefAP, including the binarized threshold $\theta$ and the top-$k$ selected attention heads.  In (c), we show the results using different binarized thresholds $\theta$. When $\theta = 0.7$, it has best performance.
In (d), we show the mIoU scores of  top-$k$ selected attention heads to improve mask logits. It has best results when $k = 2$. With an increase in the number of attention heads, the performance becomes worse due to the incorporation of negative attention heads for propagation.

\noindent\textbf{Qualitative Results.} Fig. \ref{fig:full_method_comparison} shows  qualitative comparison. In top part, we compare our method with INSID3 \cite{cuttano2026insid3}. Our method can present more accurate segmentation under different scenes, such as natural, aerial, skin, and under-water situations. In bottom part, we present some mismatched cases with ground-truths (GTs). Compared to GTs, our method gives better segmentation in first two examples, and struggles to accurately segment objects with very thin or fine structure in last two cases. More qualitative results are presented in Supplementary Material.

\section{Conclusion}
\label{sec:conclusion}

We propose an efficient and high-quality training-free framework EQ-ICS for in-context segmentation. Our EQ-ICS mainly contains three novel components, including reference-target dual-branch contrast (RefDC), reference-guided attention propagation (RefAP), and target-similarity foreground recovery (TarFR). We first employ RefDC and RefAP to fully exploit the feature and attention information within reference image to generate an initial target mask. Afterwards, we explore  recovering some foreground misclassified as background using our TarFR. Extensive experiments are given on nine datasets, covering semantic, part, and personalized segmentation, significantly demonstrating  the effectiveness and efficiency of our method.

\noindent\textbf{Limitation and Future Work.}  Our method has limited segmentation accuracy at objects with very thin or fine structures. In future, we will explore incorporating multi-level visual features to better capture fine-grained details.

{
    \small
    \bibliographystyle{ieeenat_fullname}
    \bibliography{main}
}

\end{document}